\documentclass{article}

\usepackage{microtype}
\usepackage{graphicx}
\usepackage{subcaption}
\usepackage{booktabs} 
\usepackage{multirow}
\usepackage{array}
\usepackage{xcolor}
\usepackage{colortbl}
\usepackage{arydshln}
\usepackage{siunitx}
\usepackage{pifont}
\definecolor{tickfg}{HTML}{5763DB} 
\newcommand{\tick}{\textcolor{tickfg}{\ding{51}}}
\newcommand{\cmark}{\tick}              
\newcommand{\nmark}{\textcolor{black!30}{--}}  
      
\definecolor{oursbg}{HTML}{E6F7FD}  
\definecolor{dashgray}{HTML}{8E9396} 
\newcommand{\oursdash}{\noalign{\global\arrayrulewidth=0.5pt}\arrayrulecolor{dashgray}\cdashline{2-11}\arrayrulecolor{black}\noalign{\vskip0.5pt\global\arrayrulewidth=0.4pt}}
 
\newcommand{\best}{\bfseries}
\newcommand{\cevr}{\textbf{CEVR}} 
\usepackage{algorithm}
\usepackage{algorithmic}
\usepackage{listings}
\lstdefinestyle{prompt}{basicstyle=\ttfamily\footnotesize, columns=fullflexible,
  keepspaces=true, breaklines=true, breakindent=0pt, frame=single, framesep=6pt,
  xleftmargin=6pt, xrightmargin=6pt, aboveskip=8pt, belowskip=8pt}

\usepackage{hyperref}

\usepackage[preprint]{icml2027}

\usepackage{amsmath}
\usepackage{amssymb}
\usepackage{mathtools}
\usepackage{amsthm}

\usepackage[capitalize,noabbrev]{cleveref}

\theoremstyle{plain}

\theoremstyle{definition}

\theoremstyle{remark}

\usepackage[textsize=tiny]{todonotes}

\icmltitlerunning{Image to Code to Image: Bridging the Photorealism Gap with Coding Agent Harness}

\begin{document}

\twocolumn[
    \icmltitle{Image to Code to Image: Bridging the Photorealism Gap \\ with Coding Agent Harness}
  \icmlsetsymbol{equal}{*}

  \begin{icmlauthorlist}
    \icmlauthor{Jiacheng Cui}{mbzuai}
    \icmlauthor{Xinyue Bi}{mbzuai}
    \icmlauthor{Jiacheng Liu}{mbzuai}
    \icmlauthor{Xiaohan Zhao}{mbzuai}
    \icmlauthor{Zhiqiang Shen}{mbzuai}
  \end{icmlauthorlist}

  \icmlaffiliation{mbzuai}{Department of Machine Learning, Mohamed bin Zayed University of Artificial Intelligence, Abu Dhabi, UAE}

  \icmlcorrespondingauthor{Zhiqiang Shen}{zhiqiang.shen@mbzuai.ac.ae}

  \icmlkeywords{Machine Learning, ICML}

  \vskip 0.3in
]

\printAffiliationsAndNotice{}

\begin{abstract}
Modern image generation relies on implicit visual representations by GANs, diffusion or autoregressive models, which synthesize pixels without explicit objects, lights or camera, so their output cannot be verified or corrected except by generating again. We explore an alternative paradigm: {\bf code as an executable visual representation} ({\bf CEVR}) implemented through an {\em Image-to-Code-to-Image} framework, in which coding agents generate images through structured scene construction, physical rendering, and iterative refinement. Despite its interpretability, editability, and verifiability, code-based image generation exhibits a substantial photorealism gap. We argue that much of this realism gap is a harness gap. 
To bridge it, we introduce a photographic agentic harness integrating three essential components: a physical world, a photographic camera, and a critical eye.
The harness enables physically grounded scene construction, photographic rendering, and feedback-driven code refinement, without generative models or external assets. Across four frontier coding agents and 12,790 real photographs from ten ImageNet-1K scene categories, \cevr{} reduces KD-DINOv2 by 41-61\% and CMMD by 4-17\% relative to a Canvas~2D harness.
Although a realism gap remains, our findings highlight the potential of CEVR and establish agentic harness design as a promising direction for photorealistic image generation. Code is available at \url{https://github.com/Jiacheng8/CEVR}.
\end{abstract}

\vspace{-0.1in}
\section{Introduction}
\label{sec:intro}

\begin{figure*}[t]
  \centering
  \includegraphics[width=\textwidth]{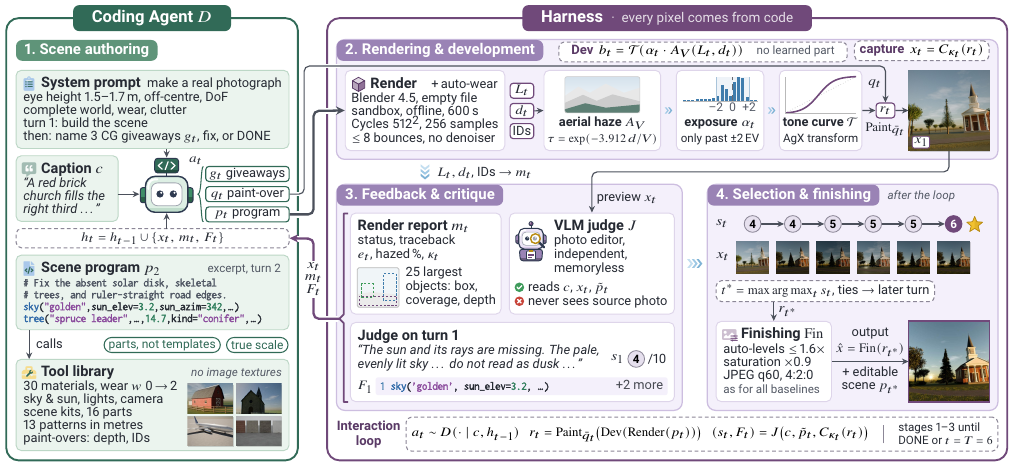}
  \caption{\textbf{Overview of \cevr{}, our photographic harness.} Each turn, the coding agent writes a Blender scene script with our tool library (1), which is path
    traced and developed like a photograph (2); a render report and a VLM judge
    that never sees the source photograph return three code-level fixes (3). The
    highest-scoring of at most six turns is finished like every baseline into the output (4).}
  \label{fig:pipeline}
\end{figure*}

Image generation has been driven by models that learn to synthesize pixels, from
adversarial networks to diffusion and autoregressive models~\citep{goodfellow2014generative,ho2020denoising,rombach2022high,saharia2022photorealistic,ramesh2021zero}.
Their samples can look photographic, but the process that produces them is uninterpretable: the
output carries no explicit objects, lights or camera, so its content can only be
assessed from outside, typically by a learned model such as a vision-language
model (VLM), and edited by generating again.
Another line of work represents an image as a program~\citep{ellis2018graphicsprograms}. Language models can write such programs directly~\citep{bubeck2023sparks,sharma2024visioncheckup,vinker2025sketchagent}, and
\citet{zhou2026howfar} study coding agents that write, render and revise
drawings in Canvas~2D, SVG or Blender. Code makes generation verifiable: one can run
the program, inspect and measure every object in it, and trace any error to a line and
fix it. What it does not guarantee is that the result looks real. Against a
commercial image generator, the strongest harness of \citet{zhou2026howfar} wins
92.0\% of comparisons on symbols but only 13.0\% on scenes.

In this work, we study {\em code as an executable visual representation} ({\bf CEVR}), an alternative paradigm in which images are represented by executable programs that describe their underlying visual and physical structures. Unlike pixels or continuous latent embeddings, code provides a compositional and semantically structured representation of visual content, explicitly specifying geometry, materials, textures, spatial relationships, lighting, and imaging configurations.

{\bf Why do coded scenes lack realism?} Neither more effort nor a better renderer
resolves it: four times the revision budget wins just 50.5\% against the standard
one, and a Blender harness, whose light transport is computed rather than drawn,
still wins only 24.0\% on light transport and 15.2\% on materials~\citep{zhou2026howfar}. A path tracer is only as realistic as the scene it is given,
which points to what surrounds it: what the agent can place in the scene, how radiance
becomes a photograph, and whether anyone notices that the result looks artificial. No
study isolates these factors. MaLiang-Harness \citep{zhao2026maliang} calls for
controlled comparisons, and other pipelines
\citep{huang2026infinidream,wang2026scenecode,vibeprevisbench2026,demofoundry2026,ye2026genclaw}
obtain realism from expert generators, retrieved meshes or generative re-rendering
rather than from the scene code that the agent writes itself.

We argue that much of the realism gap is a \emph{harness gap}. A photograph
presupposes a \emph{world} of weathered materials at true scale, a \emph{camera} that
turns light into an exposed and toned image, and an \emph{eye} that catches what looks
wrong. A canvas supplies none of the three and a raw renderer only light transport, so
the agent must write everything else from scratch and judge its own output. This
makes two testable predictions with the agent held fixed: a renderer alone should
leave most of the gap open, and a harness that supplies all three should close
substantially more of it.

Our photographic harness, \cevr{} (\cref{fig:pipeline}), supplies each in turn. Textured parts at
true scale provide the world and leave composition to the agent. Path tracing followed
by haze, metering and tone mapping provides the camera. A render report and an
independent VLM judge, which never sees the source photograph, provide the eye and
return fixes at the level of code. No generative model or external asset enters the
loop, so every pixel remains programmatic.

We test both predictions on a new curated dataset of 12,790 real photographs from ten ImageNet-1K scene classes~\citep{deng2009imagenet}, with 100 held-out captions. Relative to Canvas~2D, \cevr{}
lowers KD-DINOv2~\citep{stein2023exposing} by 48\%, 41\%, 58\% and 61\% with astra-6.2, sol-6.2, Opus~5.5 and Fable~5.2, respectively. The corresponding CMMD reductions~\citep{jayasumana2024cmmd} are 13\%, 17\%, 4\% and 7\%. Raw Blender achieves only 28-48\% of the KD gain, and \cevr{} with any agent has a lower KD than either baseline with any agent. With astra-6.2 and sol-6.2, \cevr{} stays best on both metrics when any one class is left out, and no single component accounts for the gain: adding our judge to Canvas~2D lowers KD by only 0.068, out of a difference of 0.454.

Our contributions are:
\begin{itemize}
  \setlength{\itemsep}{1pt}
  \item A controlled study of four frontier agents that separates the agent, the renderer and the rest of the harness as sources of photographic realism in scenes.
  \item A photographic harness that bridges the photorealism gap through physically grounded scene construction, photographic image formation, and feedback-driven code refinement, while preserving an explicit, executable, and editable scene representation.
    \item An evaluation that compares the distribution of generated images with that of real photographs, with ablations showing that no single component accounts for the gain and a leave-one-class-out analysis showing that no single class does.
\end{itemize}

\section{Related Work}
\label{sec:related}

\noindent{\bf Coding agents that draw and build scenes.}
Images have long been represented as programs~\citep{ellis2018graphicsprograms};
dedicated models generate vector graphics~\citep{rodriguez2025starvector,yang2025omnisvg,wang2026internsvg}, and
general-purpose language models draw by writing code~\citep{bubeck2023sparks,sharma2024visioncheckup,vinker2025sketchagent}.
\citet{zhou2026howfar} benchmark coding agents on Canvas~2D, SVG, GUI and
Blender harnesses. In 3D, agents write Blender programs to plan
layouts~\citep{hu2024scenecraft}, call procedural generators~\citep{sun2025threedgpt}, edit materials and lighting~\citep{huang2024blenderalchemy,gu2025blendergym}, build assets~\citep{ll3m2025,lin2026procedura,wang2026adsl}, and reconstruct scenes from images~\citep{yin2026viga,he2026thinkinginblender}, while benchmarks find raw Blender code
error-prone~\citep{gao2026threedcodebench,fang2026blenderworld}. These systems
target layout, geometry or reconstruction rather than photographic appearance, and
scenes coded from scratch are reported to look less photoreal than expert-generated
ones~\citep{huang2026infinidream,wang2026scenecode}. Concurrently, MaLiang-Harness~\citep{zhao2026maliang} builds a multi-backend construct--inspect--revise loop that
may use generated or retrieved images, and notes that a richer renderer's
realism gain still needs a controlled comparison. We provide one, from
captions alone and without external assets or generative models.

\noindent{\bf Where photorealism comes from.}
A photograph needs a believable world and camera-like image formation. Procedural
systems obtain the world through expert-written generators~\citep{muller2006procedural,raistrick2023infinigen,deitke2022procthor} and
synthetic-data pipelines through curated assets~\citep{richter2016playing,greff2022kubric,denninger2023blenderproc,roberts2021hypersim},
with weathered materials as a key cue~\citep{dorsey2008appearance}; image formation
rests on physically based light transport~\citep{kajiya1986rendering}
and photographic tone reproduction and camera processing~\citep{reinhard2002tone,brooks2019unprocessing}. The remaining gap is closed by
randomization or learned enhancement~\citep{tobin2017domain,richter2021epe}, or by
generative models that re-render code-driven proxies~\citep{vibeprevisbench2026,demofoundry2026} or are orchestrated by agents~\citep{yang2024idea2img,ye2026genclaw,chu2026visiondirector}. Here every
pixel is programmatic, with no generative model, external asset or learned
enhancer, so realism must come from the agent's code and how the harness
renders and develops it.

\noindent{\bf Harnesses and feedback loops.}
Following \citet{liu2026agenticgraphics}, we view an agentic graphics system as a
specification, a base model, a harness, and a graphics interface with its tooling.
Tool use and code actions make language models effective agents~\citep{yao2023react,wang2024codeact}; redesigning only the agent--computer
interface substantially improves the same model on software tasks~\citep{yang2024sweagent}, and recent studies attribute benchmark scores jointly to
model and harness and ask whether harness gains elicit or expand capability~\citep{zhang2026modelorharness,kim2026elicitation}. Self-feedback and model judges,
which critique and rank an agent's outputs, are standard components~\citep{madaan2023selfrefine,zheng2023judge,vibevideoagent2026}.
We bring this model-fixed view to visual generation. Holding the coding agent, turn limit and resolution fixed, we vary only the harness, and a raw-renderer control separates what the renderer contributes from what the rest of the harness adds, a split that prior work on agentic image generation leaves untested.

\section{Method}
\label{sec:method}

The harness supplies the world, the camera and the eye in four modules (\cref{fig:pipeline}): scene authoring (\cref{sec:authoring}),
rendering and development (\cref{sec:rendering}), feedback and critique
(\cref{sec:feedback}), and selection and finishing (\cref{sec:selection}).
\cref{tab:giveaways} maps common giveaways to these modules.

\noindent{\bf Problem setup.}
A harness $H$ lets a coding agent $D$ write code for at most $T=6$ turns and maps
a caption $c$ to a $512\times512$ image $\hat{x}=H_D(c)$. Holding $D$, $T$ and
the resolution fixed, we compare harnesses by how far their outputs lie from real
photographs in distribution,
\begin{equation}
  \Delta(H)=\mathrm{dist}\big(P_H,\,P_{\mathrm{real}}\big),
  \label{eq:gap}
\end{equation}
where $P_H$ is the distribution of $H_D(c)$ over captions $c\sim P_{\mathrm{cap}}$
and $\mathrm{dist}$ is estimated with the metrics of \cref{sec:experiments}. Every
pixel of $\hat{x}$ comes from code: the harness uses no generative model, neural
enhancer, external asset or evaluation network such as CLIP or DINOv2, and never
accesses $P_{\mathrm{real}}$, $\mathrm{dist}$ or a caption's source photograph.

\noindent{\bf Interaction loop.}
Each turn $t$ runs the four modules of \cref{fig:pipeline} (\cref{alg:harness},
Appendix~\ref{app:algorithm}):
\begin{equation}
  \begin{alignedat}{2}
    a_t &\sim D(\cdot\mid c,\,h_{t-1}) &\quad& \text{\footnotesize authoring}\\
    r_t &= \mathrm{Paint}_{\bar{q}_t}\big(\mathrm{Dev}(\mathrm{Render}(p_t))\big)
      &\quad& \text{\footnotesize rendering}\\
    (s_t,F_t) &= J\big(c,\,\tilde{p}_t,\,C_{\kappa_t}(r_t)\big)
      &\quad& \text{\footnotesize critique}\\
    \hat{x} &= \mathrm{Fin}(r_{t^\ast}) &\quad& \text{\footnotesize selection}
  \end{alignedat}
  \label{eq:loop}
\end{equation}
The coding agent reads the caption and the history $h_{t-1}$ and replies
$a_t=(g_t,p_t,q_t)$: a complete Blender Python scene program $p_t$, an optional Canvas~2D paint-over $q_t$ and,
before any code, the three most computer-generated aspects $g_t$ of the previous
photo (none at $t=1$). The harness renders and develops $p_t$, keeps the previous
render if $p_t$ fails, and adds the paint-overs $\bar{q}_t$ accepted since the
last successful render, giving the raw image $r_t$. The coding agent and the judge see a capture preview $x_t=C_{\kappa_t}(r_t)$ of the camera $\kappa_t$ declared in $p_t$. The judge returns a realism score $s_t$ and three fixes $F_t$,
and the history grows by $F_t$, $x_t$ and a render report $m_t$. The loop ends at \textsc{done} or $t=T$; the output finishes the latest
best-scored turn, $t^\ast=\max\operatorname{arg\,max}_{t}s_t$.

\begin{table*}[t]
  \caption{Common giveaways of computer-generated images and failures of the
    agent loop (below the line), with the harness components that target them.
    \tick\ marks the modules of \cref{fig:pipeline} that contribute.
    $^\dagger$Shared with the Raw Blender baseline (\cref{sec:experiments}).}
  \label{tab:giveaways}
  \centering
  \resizebox{0.92\textwidth}{!}{
  \begin{tabular}{lccccl}
    \toprule
    Problem & Authoring & Rendering & Feedback & Selection
      & Harness components \\
    \midrule
    Flat, implausible light & \cmark & \cmark & \nmark & \nmark
      & sky and lights, path tracing$^\dagger$, metering \\
    Too clean, too new & \cmark & \cmark & \nmark & \nmark
      & wear levels, rust streaks, auto-wear \\
    Plastic, wrong scale & \cmark & \nmark & \nmark & \nmark
      & 30 materials, true-scale parts \\
    Too regular, repeated & \cmark & \nmark & \cmark & \nmark
      & parts not templates, scattering, judge \\
    Incomplete world & \cmark & \nmark & \cmark & \nmark
      & complete-world rules, scene kits, object list \\
    No atmosphere & \cmark & \cmark & \nmark & \nmark
      & fog, aerial perspective \\
    CG tone, exposure & \nmark & \cmark & \nmark & \cmark
      & AgX tone curve$^\dagger$, metering, finishing$^\dagger$ \\
    Unphotographic camera & \cmark & \nmark & \cmark & \nmark
      & lens and DoF, camera rules, judge \\
    \midrule
    Unnoticed flaws & \cmark & \nmark & \cmark & \nmark
      & self-critique, judge fixes, object list \\
    Later turns regress & \nmark & \nmark & \nmark & \cmark
      & best-turn selection \\
    \bottomrule
  \end{tabular}}
\end{table*}

\subsection{Scene Authoring}
\label{sec:authoring}

\noindent{\bf Prompt.}
The system prompt (about 2,600 words; Appendix~\ref{app:prompts}) asks for a
photograph taken by a real camera, not an illustration or a product render,
faithful to the caption's capture conditions and not beautified. It spells out
what makes a whole frame read as a photograph: one plausible lighting situation;
a photographer's position and lens (eye height 1.5--1.7\,m, off-center framing,
slight tilt, cropped edges, depth of field); a complete world; layered depth;
wear and clutter; and restrained saturation. The first program builds the whole
scene; later turns name $g_t$ before rewriting the full program, applying the
judge's fixes first.

\noindent{\bf Tool library.}
Programs run with a preloaded library of procedural geometry and shader nodes,
with no image texture or external asset. Its material function covers 30 kinds,
from paint and rust to asphalt and foliage, with a wear level $w$ from 0 (new) to
2 (old and dirty): color, roughness and relief vary over space, and grime gathers
in crevices as $w$ grows. The library also provides primitives and terrain-aware
scattering; a physical sky and sun with presets from sunny to night and a
visibility distance $V$; lights in watts; and a camera with full-frame focal
length, f-number and focus distance. Scene kits build terrain, forests, streets, rooms, water
and fog, and 16 textured parts supply walls with doors and windows, roofs, hulls,
wheels, rocks and more. Part surfaces use 13 patterns sized in meters, from brick
to slate roofing, with seams and rust streaks. Paint-overs $q_t$ draw on the
render with Canvas~2D using depth and object masks and serve for small details (in 38\% and 16\% of the final images with astra-6.2 and sol-6.2, respectively).

Two principles guide the library. It offers \emph{parts, not templates}: no
function builds a bridge, church or truck, so the agent composes every scene and
two bridges need not look alike. And it keeps \emph{true scale}: patterns and
parts have physical sizes, so a wall reads at the right size from any distance.
Composition is left to the agent, which \citet{zhou2026howfar} found
structurally faithful but not photorealistic.

\subsection{Rendering and Development}
\label{sec:rendering}

\noindent{\bf Rendering.}
Each program runs in a fresh Blender~4.5 process that
starts from an empty file, in a sandbox without network or access to data and
credentials, under a 600\,s limit, so $\mathrm{Render}(p_t)$ depends on $p_t$
alone. The harness then enforces the render settings: Cycles path tracing~\citep{kajiya1986rendering} at $512\times512$ with 256 adaptive samples and up to
8 bounces. We use no denoiser, as denoisers are neural networks; indirect light
is clamped and glossy reflections are blurred to suppress fireflies. Besides the
radiance $L_t$, the render returns per-pixel depth $d_t$ and object identity,
which feed the render report and paint-over masks.

\noindent{\bf Development.}
An untouched path-traced scene still looks like clean computer graphics, so
$\mathrm{Dev}$ develops the render like a camera, with no learned component:
\begin{equation}
  b_t=\underbrace{\mathcal{T}}_{\text{tone curve}}\Big(
    \underbrace{\alpha_t}_{\text{exposure}}\cdot
    \underbrace{A_V(L_t,d_t)}_{\text{aerial haze}}\Big).
  \label{eq:dev}
\end{equation}
Before rendering, \emph{auto-wear} gives materials that the agent builds
directly in Blender, rather than through the material function, slight spatial
variation in color, roughness and relief; the agent can disable it per material.
\emph{Aerial haze} applies when the scene uses the physical sky. Following
Koschmieder's law, each pixel covered by geometry keeps the fraction
$\tau=e^{-3.912\,d/V}$ of its radiance that survives the distance $d$ and gains
airlight from the horizon sky color $L_{\mathrm{h}}$,
\begin{equation}
  A_V(L,d)=\underbrace{\tau L}_{\text{attenuated scene}}
    +\underbrace{(1-\tau)\,L_{\mathrm{h}}}_{\text{airlight}},
  \label{eq:haze}
\end{equation}
where $3.912=-\ln 0.02$ makes the visibility $V$ the distance at which contrast
falls to 2\%. \emph{Exposure} follows a light meter: from the center-weighted
log-average luminance $\bar{Y}_t$ of the hazed image~\citep{reinhard2002tone},
the harness computes how many stops $e_t$ the frame is off a normally exposed
photo and corrects only the excess beyond $\pm2$\,EV,
\begin{equation}
  e_t=\log_2\frac{\bar{Y}_t}{0.18},\qquad
  \alpha_t=2^{\,\mathrm{clip}(e_t,-2,2)-e_t},
  \label{eq:meter}
\end{equation}
so the program's own exposure survives within that range; $e_t$ is also reported
to the agent. Finally, $\mathcal{T}$ is the AgX view transform, by default with a
medium-high-contrast look.

\subsection{Feedback and Critique}
\label{sec:feedback}

\noindent{\bf Capture preview.}
The coding agent and the judge see $x_t=C_{\kappa_t}(r_t)$, which simulates the camera
declared by the program's \texttt{capture()} call: lens blur and chromatic
aberration, resampling to the sensor resolution, exposure and white balance,
bloom, saturation, vignetting, sharpening, seeded sensor noise and JPEG
compression at sensor resolution, then upsampling back to $512\times512$.
Without a declared camera, a casual consumer-camera preset is used.

\noindent{\bf Render report.}
The report $m_t$ lists the status of every code block, with a traceback on
error; the meter reading $e_t$ and the hazed fraction of the frame; a
description of $\kappa_t$; and the 25 visible objects that cover most of the
frame, each with screen box, pixel coverage and median depth. These numbers expose what 512 pixels hide: in one run, the
nearest hillside covered 89.5\% of the frame at a median depth of 17\,m, so the camera was buried in the terrain.

\noindent{\bf Independent judge.}
A separate VLM $J$, outside the coding agent's context, acts as a photo editor.
From the caption, the preview $x_t$ and the program $\tilde{p}_t$, which is
$p_t$ or, beyond 8,000 characters, its camera, light, sky and capture calls, it returns a
realism score $s_t\in\{1,\dots,10\}$ and three fixes $F_t$. $J$ is memoryless:
it never sees the source photograph, the reference set or its own earlier critiques, which anchored its scores in an early test. Its instructions list
the image giveaways of \cref{tab:giveaways} other than tone and exposure, plus
mismatch with the caption. Each fix names the call or line and the new
value or code, and must be achievable without external assets or overridden settings. Malformed output is retried once, and a failed call leaves turn
$t$ unscored.

\subsection{Selection and Finishing}
\label{sec:selection}

\noindent{\bf Stopping and selection.}
The coding agent is told to reply \textsc{done} only when nothing in the photo still
looks computer-generated; otherwise the loop runs for all $T=6$ turns. Each turn
rewrites the whole program, so a later turn can undo an earlier fix, and the coding agent, which keeps only the two latest images in context, may not notice. We therefore output the best-scored turn (\cref{eq:loop}) rather than the last
one, breaking ties toward the later turn, which has absorbed more critique, and compare both in \cref{sec:experiments}. Since the judge is
memoryless (\cref{sec:feedback}), its scores are comparable across turns.
Selection adds no cost and never touches the evaluation: the judge sees neither the
reference photographs nor the evaluation networks and metrics of
\cref{sec:experiments}.

\noindent{\bf Finishing.}
The reference photographs passed through a camera's processing,
which adjusts tone and color~\citep{brooks2019unprocessing}, and are stored as
JPEG files, whereas a render is stored losslessly. $\mathrm{Fin}$ reproduces this last stage with a
fixed step: auto-levels that stretch the 0.5th and 99.5th luminance percentiles
to the full range with one gain shared by all channels and capped at 1.6,
saturation scaled by 0.9, and JPEG compression at quality 60 with 4:2:0 chroma
subsampling. Its parameters were swept on Imagenette development images and frozen before the test run; the step itself is deterministic and uses no network. We apply it to
$r_{t^\ast}$, not $x_{t^\ast}$ (whose camera varies by program), and identically
to every baseline, so the main comparison isolates the harness;
\cref{sec:experiments} also reports results without it, to show how much of
the gain finishing alone accounts for.

\noindent{\bf Output.}
Besides the finished image, the harness returns the program that produced it,
$p_{t^\ast}$ with any accepted paint-overs. Unlike a generated image, this
program is an editable scene: objects, materials, lights and camera are explicit calls that can be changed and re-rendered at any resolution. Each run also leaves a trace of previews, scores and fixes.

\section{Experiments}
\label{sec:experiments}

\begin{table*}[t]
  \caption{\textbf{Distribution gap to real photographs on the ten scene classes} ($n=100$ captions; KID $\times10^{3}$,
    Coverage $\times100$). All harnesses share the turn limit, resolution and finishing.
    \emph{Real photographs} give the floor at this sample size. Best per agent in bold.}
  \label{tab:main}
  \centering
  \resizebox{0.9\textwidth}{!}{
  \begin{tabular}{ll S[table-format=-1.3] S[table-format=-1.3] S[table-format=-1.2] S[table-format=1.3]
      S[table-format=4.0] S[table-format=3.1] S[table-format=1.3] S[table-format=1.3] S[table-format=1.2]}
    \toprule
    & & \multicolumn{4}{c}{Kernel distance $\downarrow$} & \multicolumn{2}{c}{Fr\'echet distance $\downarrow$}
      & \multicolumn{3}{c}{DINOv2 manifold $\uparrow$} \\
    \cmidrule(lr){3-6}\cmidrule(lr){7-8}\cmidrule(lr){9-11}
    Coding Agent & Harness & {CMMD} & {KD} & {KID} & {Color KD} & {DINOv2} & {CLIP} & {Realism} & {Recall}
      & {Coverage} \\
    \cmidrule(lr){1-11}
    \multicolumn{2}{l}{\textit{Real photographs}} & -0.015 & -0.028 & -0.98 & 0.047 & 1453
      & 78.1 & 0.909 & 0.951 & 3.75 \\
    \midrule
    \multirow{3}{*}{astra-6.2}
      & Canvas~2D & 1.050 & 0.874 & 8.05 & 1.609 & 1839 & 136.7 & 0.757 & 0.602 & 0.73 \\
      & Raw Blender & 1.037 & 0.698 & 9.91 & 1.073 & 1829 & 138.7 & 0.764 & 0.620 & 0.73 \\
    \oursdash
    \rowcolor{oursbg}
    \cellcolor{white} & \cevr{} & \best 0.911 & \best 0.457 & \best 7.07 & \best 0.385
        & \best 1742 & \best 129.4 & \best 0.788 & \best 0.756 & \best 1.27 \\
    \specialrule{\lightrulewidth}{0pt}{\belowrulesep}
    \multirow{3}{*}{sol-6.2}
      & Canvas~2D & 1.133 & 0.872 & 7.49 & 1.808 & 1847 & 140.3 & 0.729 & 0.522 & 0.76 \\
      & Raw Blender & 0.993 & 0.770 & 7.35 & 0.747 & 1846 & 136.0 & 0.750 & 0.613 & 0.83 \\
    \oursdash
    \rowcolor{oursbg}
    \cellcolor{white} & \cevr{} & \best 0.935 & \best 0.513 & \best 5.69 & \best 0.327
        & \best 1777 & \best 131.5 & \best 0.774 & \best 0.736 & \best 1.02 \\
    \specialrule{\lightrulewidth}{0pt}{\belowrulesep}
    \multirow{3}{*}{Opus~5.5}
      & Canvas~2D & 1.197 & 1.558 & 29.59 & 6.267 & 2119 & 145.8 & 0.682 & 0.410 & 0.41 \\
      & Raw Blender & 1.317 & 1.132 & 48.49 & 1.886 & 2092 & 153.3 & 0.684 & 0.480 & 0.49 \\
    \oursdash
    \rowcolor{oursbg}
    \cellcolor{white} & \cevr{} & \best 1.150 & \best 0.662 & \best 14.58 & \best 0.221
        & \best 1859 & \best 142.8 & \best 0.746 & \best 0.579 & \best 0.92 \\
    \specialrule{\lightrulewidth}{0pt}{\belowrulesep}
    \multirow{3}{*}{Fable~5.2}
      & Canvas~2D & 1.161 & 1.327 & 23.26 & 7.556 & 2022 & 143.3 & 0.701 & 0.448 & 0.46 \\
      & Raw Blender & 1.206 & 0.942 & 26.42 & 2.127 & 1954 & 144.2 & 0.720 & 0.552 & 0.70 \\
    \oursdash
    \rowcolor{oursbg}
    \cellcolor{white} & \cevr{} & \best 1.082 & \best 0.518 & \best 9.39 & \best 0.220 & \best 1817 & \best 136.2 & \best 0.758 & \best 0.710 & \best 1.13 \\
    \specialrule{\heavyrulewidth}{0pt}{\belowbottomsep}
  \end{tabular}}
\end{table*}

\subsection{Experimental Setup}
\label{sec:setup}

\noindent{\bf Data.}
We use ten scene classes of ImageNet-1K~\citep{deng2009imagenet}, one per broad scene type, fixed before any run on them and partly by where we expected gains: alp, lakeside, church, suspension bridge,
barn, garbage truck, container ship, airliner, greenhouse and water tower. From
the training images of each class we hold out 20 photographs for testing and one
for a pilot run; the remaining 12,790 photographs form the reference set. For ten of
the test photographs per class, Claude Sonnet~5.5 writes a caption, asked for 60--100 words, giving 100 captions of 82--127 words. The pilot served only to find bugs and is excluded. Neither the coding agent nor the judge sees a test or reference photograph; both see only the caption, the code and its renders.

\noindent{\bf Protocol.}
The loop, judge, development and finishing are developed on images outside the test set, mostly from Imagenette, which shares the classes church and garbage truck. The part library is written after the classes were chosen, for objects common in them, without the test photographs; it is a class-level prior. After the pilot we fix bugs (digit normalization, rock and water functions) and tell the judge not to suggest overridden changes; the harness is then frozen.

\noindent{\bf Coding agents.}
We run every harness with each of four frontier models: astra-6.2,
sol-6.2, Claude Opus~5.5 and Claude Fable~5.2, all of which read images, as the
loop requires. Each reasons at medium effort, or the closest setting its API offers, with up to 32k output tokens per turn (4k for the judge). For each agent, all harnesses
share these settings, at most $T=6$ turns and $512\times512$ output, but the
turns used and the cost differ (\cref{tab:cost}).

\noindent{\bf Harnesses.}
\emph{Canvas~2D} is the strongest harness of \citet{zhou2026howfar}, where the
coding agent paints with JavaScript Canvas~2D calls. \emph{Raw Blender} keeps the same
loop and a prompt modeled on the Canvas~2D one, but the coding agent writes raw Blender
Python, rendered in our sandbox with the same Cycles settings and the AgX view
transform. It has no tool library, development, render report, paint-over, judge
or selection, and shares with \cevr{} only the renderer, view transform and
finishing (marked $\dagger$ in \cref{tab:giveaways}). \emph{\cevr{}} is the harness of
\cref{sec:method}, with sol-6.2 as the judge for every agent; when sol-6.2 is also the agent, the judge is a separate call. The baselines are asked to ``draw the following picture'', \cevr{} to ``create a photograph''; this wording is part of the harness. \cevr{} is evaluated on its best-scored turn and the baselines, which have no judge, on their last turn, all finished identically; for \cevr{}, the last turn differs for a quarter of the images, which barely changes the results.

\noindent{\bf Metrics.}
We measure only distances between distributions: each set of 100 generated
images is compared with the reference set (\cref{tab:main}). The primary metrics are CMMD~\citep{jayasumana2024cmmd}, with an
RBF kernel ($\sigma=10$, scaled by 1000) on CLIP ViT-L/14-336 features~\citep{radford2021clip}, and KD-DINOv2 (KD for short)~\citep{stein2023exposing}, with a cubic
polynomial kernel on DINOv2-L CLS features~\citep{oquab2024dinov2}. Both are
unbiased MMD$^2$ estimates~\citep{gretton2012mmd} and can be slightly negative
for close distributions. We further report KID~\citep{binkowski2018kid} on Inception features~\citep{szegedy2016inception},
computed with clean-fid~\citep{parmar2022cleanfid}; Color KD, the same kernel distance on 17 Lab and saturation statistics; Fr\'echet distances~\citep{heusel2017fid} on the CLIP
and DINOv2 features, which are biased upward at 100 images and are compared only
at equal sample size; and, on DINOv2 features, the mean realism score and the
recall of \citet{kynkaanniemi2019pr} and the coverage of \citet{naeem2020dc}. CMMD and KD were fixed in advance; all others except KID were chosen after the run from a larger battery and are descriptive. Precision and density are in Appendix~\ref{app:results}. As a floor, we evaluate the 100 source photographs of the captions with the same metrics and sample size.

\noindent{\bf Reporting.}
Ablations use astra-6.2, on 50 fixed captions (five per class) when the loop must be rerun and on all 100 otherwise. Cost and time are in Appendix~\ref{app:results}.

\begin{figure*}[t]
  \centering
  \includegraphics[width=\textwidth]{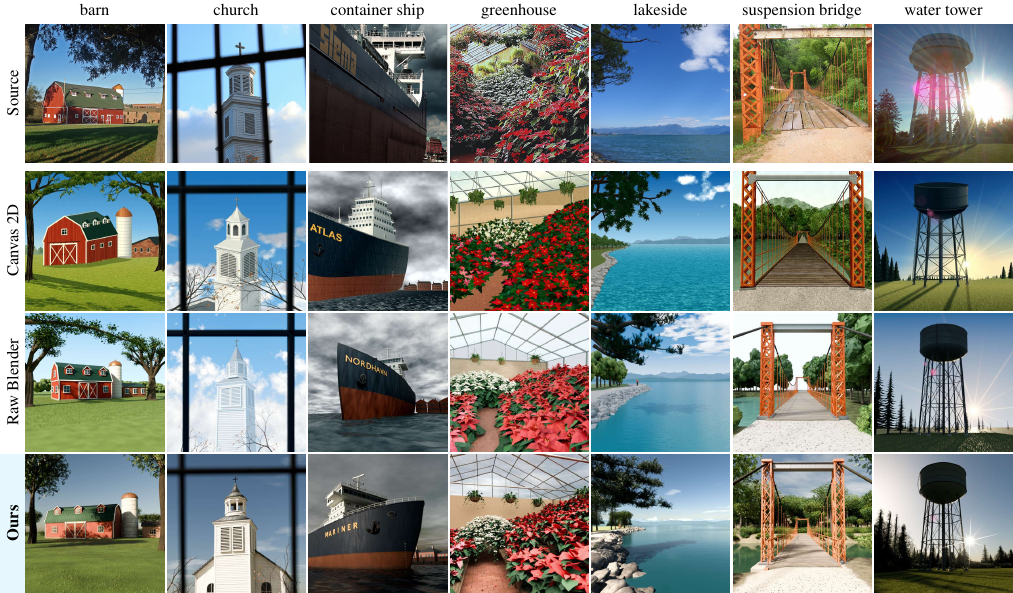}
  \caption{\textbf{Qualitative comparison} (astra-6.2). \emph{Source} is the photograph the caption was written from; no harness sees it.}
  \label{fig:qualitative}
\end{figure*}

\subsection{Main Results}
\label{sec:results}
\noindent{\bf \cevr{} against the baselines.}
\cevr{} has the best value on all nine metrics with each of the four coding agents in \cref{tab:main}. With Fable~5.2, eight improvements are significant against both baselines, tying astra-6.2 for the highest count. CMMD is the sole exception. Relative to Canvas~2D and Raw Blender, respectively, Fable~5.2 with \cevr{} lowers KD by 61\% and 45\%, and CMMD by 7\% and 10\%. All four coding agents rank the harnesses in the same order on KD, with \cevr{} first, Raw Blender second and Canvas~2D third. Opus~5.5 and Fable~5.2 both place Raw Blender last on CMMD. With astra-6.2 and sol-6.2, \cevr{} stays best on both metrics when any one class is left out (Appendix~\ref{app:results}). The last turn instead of the best-scored one gives nearly the same result (KD 0.462 and 0.515, CMMD 0.909 and 0.939, for astra-6.2 and sol-6.2).

\noindent{\bf Renderer alone.}
Raw Blender helps less, and less consistently. With astra-6.2 it changes CMMD by
only 1\% (1.037 against 1.050), lowers KD by 20\%, and is worse than Canvas~2D on KID
(9.91 against 8.05) and FD-CLIP (138.7 against 136.7). With sol-6.2 it lowers both
primary metrics by 12\%, but FD-DINOv2 barely moves (1846 against 1847). With Opus~5.5 it lowers KD by 27\% but raises CMMD by 10\% and KID from 29.59 to 48.49. A
renderer thus brings some gain, but for KD most of the gain of \cevr{} comes from
the rest of the harness (58\%, 72\%, 52\% and 52\% for astra-6.2, sol-6.2, Opus~5.5 and Fable~5.2, respectively). Color is the exception: Raw Blender alone lowers Color KD from 1.808 to 0.747 with sol-6.2 and from 6.267 to 1.886 with Opus~5.5, most of the way to \cevr{}.

\noindent{\bf Harness against agent.}
On KD, the harness matters more than the agent: \cevr{} with any agent beats either baseline with any agent (at most 0.662, against at least 0.698), and the range of KD across coding agents shrinks from 0.686 on Canvas~2D to 0.205 on \cevr{}. On CMMD the agent matters more: Opus~5.5 with \cevr{} (1.150) stays behind both astra-6.2 and sol-6.2 with any harness, including Canvas~2D.

\noindent{\bf Where the gain lies.}
The largest change is in color: Color KD falls by 76\%, 82\%, 96\% and 97\% relative to
Canvas~2D. Recall rises from 0.602 to 0.756, from 0.522 to 0.736, from 0.410 to 0.579 and from 0.448 to 0.710, so our
images also cover more of the variety of real photographs. Realism rises less, by 0.031, 0.045, 0.064 and 0.057, so the gain lies more in the spread of the set than in its typical image.

\noindent{\bf What remains.}
The gap remains wide. Of the distance from Canvas~2D to the real-photograph
floor, \cevr{} closes 78\%, 84\%, 97\% and 98\% on Color KD, 44\%, 50\%, 31\% and 52\% on recall, and 46\%, 40\%, 56\% and 60\% on KD, but only 13\%, 17\%, 4\% and 7\% on CMMD. On coverage it closes 18\%, 9\%, 15\% and 20\%. The corresponding values of 1.27, 1.02, 0.92 and 1.13 stay far below the 3.75 floor. Color
is thus closest to real photographs, while CLIP features and coverage
remain far off. The gain also has a price: an image costs \$1.10, \$0.59, \$1.00 and \$2.66 with astra-6.2, sol-6.2, Opus~5.5 and Fable~5.2, respectively, against \$0.33, \$0.12, \$0.21 and \$0.30 for Canvas~2D, partly because the baselines stop earlier. Cost alone does not explain the gain: with astra-6.2, \cevr{} without the judge costs less than Canvas~2D with it (\$0.50, \$0.65) at a far lower KD (0.448, 0.782).

\subsection{Ablations}
\label{sec:ablations}

\noindent{\bf Components.}
\Cref{tab:ablation} removes one component at a time and keeps the rest of the
harness. Removing the judge raises KD by 0.052 and removing the parts and scene
kits by 0.021, both small next to the gap of 0.454 to Canvas~2D: without its
judge, \cevr{} still reaches 0.448. No single component we remove explains
the gain. On CMMD, the variants even score slightly lower than the full harness. Raw Blender, which lacks all of them, is far behind on KD, so components may replace each other, or the gain may come from parts not ablated, such as the base library and the prompt.

\begin{table}[t]
    \caption{\textbf{Component ablations} (astra-6.2, $n=50$; KD and CMMD $\downarrow$). $\Delta$KD is relative to the full harness.}
  \label{tab:ablation}
  \centering
  \small
  \setlength{\tabcolsep}{6pt}
  \renewcommand{\arraystretch}{1.12}
  \begin{tabular}{l S[table-format=1.3] S[table-format=+1.3,retain-explicit-plus] S[table-format=1.3]}
    \toprule
    Variant & {KD} & {$\Delta$KD} & {CMMD} \\
    \midrule
    Full harness & 0.396 & {--} & 0.929 \\
    \quad w/o judge & 0.448 & +0.052 & 0.905 \\
    \quad w/o parts and scene kits & 0.417 & +0.021 & 0.903 \\
    Canvas~2D & 0.850 & +0.454 & 1.027 \\
    Canvas~2D with our judge & 0.782 & +0.386 & 0.987 \\
    \bottomrule
  \end{tabular}
  \vspace{-.1in}
\end{table}

\begin{table}[t]
  \caption{\textbf{Finishing ablation} (astra-6.2, $n=100$; KD $\downarrow$).
    Levels include the saturation scaling of 0.9.}
  \label{tab:finishing}
  \centering
  \small
  \setlength{\tabcolsep}{6pt}
  \begin{tabular}{l *{4}{S[table-format=1.3]}}
    \toprule
    Harness & {None} & {Levels} & {JPEG} & {Both} \\
    \midrule
    Canvas~2D & 1.179 & 1.089 & 0.928 & 0.874 \\
    Raw Blender & 0.977 & 0.905 & 0.748 & 0.698 \\
    \cevr{} & \best 0.698 & \best 0.668 & \best 0.474 & \best 0.457 \\
    \bottomrule
  \end{tabular}
  \vspace{-.1in}
\end{table}

\noindent{\bf Judge on Canvas~2D.}
A critic could help any harness, so we also give Canvas~2D our judge. Its KD falls from 0.850 to 0.782, by 0.068, close to the 0.052 that the judge is worth in \cevr{}. Canvas~2D with the judge still stays 0.334 behind \cevr{} without it, so critique alone does not replace the world and camera that the rest of the harness provides.

\noindent{\bf Development.}
To isolate development, we replay the output turn of each of the 100 runs with and
without haze and meter correction; AgX stays on in both. KD changes by only 0.008 and CMMD falls by 0.014 without it.
The replay leaves out any effect it has within the loop.

\noindent{\bf Finishing.}
\Cref{tab:finishing} applies each finishing step alone. JPEG compression lowers KD
by 0.22--0.25 for every harness and levels by 0.03--0.09; once JPEG is
applied, levels add only 0.02--0.05. \cevr{} has the lowest KD under all four
settings, and on KD finishing does not favor it: the step lowers Canvas~2D by
0.305, Raw Blender by 0.279 and \cevr{} by 0.241, and \cevr{} without finishing (0.698)
already equals Raw Blender with it. On CMMD the ranking does depend on finishing:
without it, Canvas~2D is best (1.189, against 1.726 for Raw Blender and 1.536 for
\cevr{}); with it, \cevr{} is (\cref{tab:main}). Finishing lowers the CMMD of the two
rendered harnesses by 0.63--0.69 but that of Canvas~2D by only 0.14, so CMMD
appears to react strongly to the clean, uncompressed look of a rendered image.

\subsection{Visualization}
\label{sec:visualization}

\noindent{\bf Harnesses.}
\Cref{fig:qualitative} compares the harnesses on the same captions, all drawn by
astra-6.2. Canvas~2D gets the content right but looks drawn: the barn has
saturated color and clean outlines, the lake is a flat turquoise sheet, and the
flowers in the greenhouse repeat as nearly identical marks. Raw
Blender fixes perspective, yet often not the light: the church nearly
vanishes into a white sky, the trees by the bridge are dense, uniform clumps, and the lawn by the barn is an even green. \cevr{} has directional sunlight that
models the church tower, shaded rocks by the lake, darker gaps between the plants in the
greenhouse and more varied trees by the bridge. Still, it frames the subject differently, its lawn is too smooth, and it can be too dark, as under the water tower.

\begin{figure}[!t]
  \centering
  \includegraphics[width=\columnwidth]{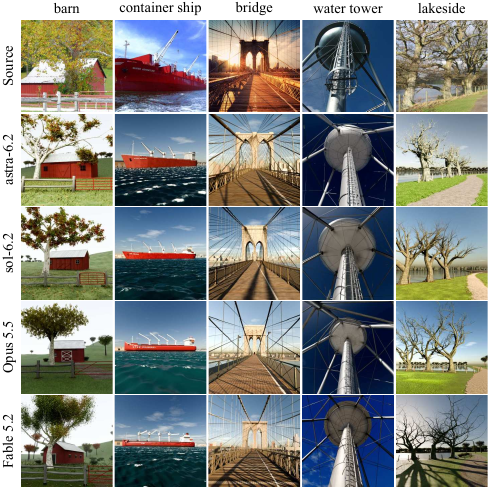}
  \caption{\textbf{\cevr{} with different coding agents} on the first caption of five classes. Rows below    \emph{Source} differ only in the coding agent.}
  \label{fig:models}
  \vspace{-.1in}
\end{figure}

\noindent{\bf Coding agents.}
\Cref{fig:models} changes only the coding agent. All four keep the viewpoint and layout
that the captions describe: a tree to the left of the barn, the deck leading to the bridge tower
and a low view up the water tower. Color and light vary more. The tree by the barn is pale with
astra-6.2, orange with sol-6.2 and green with Opus~5.5 and Fable~5.2, against the yellow autumn
leaves of the source, and Fable~5.2 turns the lakeside trees into dark, backlit silhouettes. All
four place the container ship small and far away on open water, whereas the source shows it close
up, and none reproduces the low sun behind the bridge. More examples for every coding agent and all three harnesses are
in Appendix~\ref{app:results}.

\section{Conclusion}
We studied code as an executable visual representation (CEVR) and asked why
code-drawn scenes fall short of photographs. Much of the gap lies in the
harness, not the agent: with the agent and turn limit fixed, a harness that supplies
the world, the camera and the eye lowers KD-DINOv2 by 41--61\% relative to
Canvas~2D across four coding agents, while a raw renderer gives only 28--48\% of this
gain. The gain is largest in color and image variety, rests on no single
component, and needs no generative model or external asset; every image stays an
editable program. The harness also narrows the differences between agents: the range of KD across the four agents shrinks from 0.686 on Canvas~2D to 0.205 on \cevr{}, and \cevr{} with any agent beats either baseline with any agent.The remaining distance, largest in CLIP features and coverage, shows where harnesses should improve next; so does the cost, which is 3.3 to 8.9 times that of Canvas~2D per image. Realism in code thus depends not only on the agent but also on what it draws with, how its program becomes a
photograph, and who looks critically at each rendered result.

\bibliography{main}
\bibliographystyle{icml2027}

\newpage
\appendix
\onecolumn

\begin{center}
  {\LARGE\bf Appendix}
\end{center}
\vspace{0.5em}

\section{Prompts}
\label{app:prompts}
This section gives the system prompts of the coding agent and the judge.

\noindent{\bf Prompt.}
The top level of the system prompt is reproduced below. Each \texttt{\{include:\ldots\}} line inserts
one of the six parts in \cref{tab:prompt}, and the prompt ends with the working procedure. The first
user message is ``Create a photograph of the following scene (512x512):'' followed by the caption,
and later user messages carry the feedback of each turn.

\begin{lstlisting}[style=prompt]
You create photographs as 3D scenes that Blender renders with physically based path tracing, optionally followed by a small 2D paint-over with the HTML Canvas 2D API on top of that render.

{include:prompts/shared/photo_goal.txt}

{include:prompts/paintover/photo3d.txt}

{include:prompts/paintover/stage3d_parts.txt}
{include:prompts/paintover/tools_extra.txt}
{include:prompts/paintover/parts.txt}
{include:prompts/paintover/paint.txt}
## How to work
1. First turn: one ```python block that builds the whole scene: the camera position and framing the caption implies, the main subject with the right size, position, pose and colours, the complete surroundings, the light and the materials.
2. Every later turn: first write down the 3 things that most give the current image away as computer graphics rather than a photograph (light, camera, surroundings, surfaces, colour, scale, missing clutter), then fix them with a complete new ```python script.
3. Optionally, at the end: ```javascript paint-over for small local details.
You can use both kinds of block in one reply; they run in order.

After every render an independent photo editor also reviews the photo and lists the 3 things that most give it away as computer graphics, with concrete fixes: apply them first. The final photo is the turn the editor rates most realistic.

Use your turns: reply with the single word DONE and no code only when nothing in the frame still gives the image away as computer graphics.
\end{lstlisting}

\begin{table}[!ht]
  \caption{\textbf{Parts of the coding agent's system prompt} (about 2,600 words in total).}
  \label{tab:prompt}
  \centering
  \small
  \renewcommand{\arraystretch}{1.12}
  \begin{tabular}{@{}l l p{0.5\textwidth}@{}}
    \toprule
    Part & Included file & Content \\
    \midrule
    Goal & \texttt{shared/photo\_goal.txt} & A photograph from a real camera, not an illustration or product render; reproduce the
      capture conditions in the caption and do not beautify: real photographs have imperfect
      framing and uneven light. \\
    Photographic frame & \texttt{paintover/photo3d.txt} & One physically plausible lighting situation; a photographer's position and lens
      (eye height 1.5--1.7\,m, off-center, slightly tilted, cropped edges, depth of field); a
      complete world, with ground to the horizon or a closed room; foreground, middle ground and
      background; wear and clutter; no oversaturation. \\
    3D scene and tools & \texttt{paintover/stage3d\_parts.txt} & Rules of rendering and development; interface of the base library and scene kits;
      advice to avoid \texttt{bpy.ops}, where each call takes about one second. \\
    Scene tools & \texttt{paintover/tools\_extra.txt} & Water, fog, glazing, trusses and cables. \\
    Textured parts & \texttt{paintover/parts.txt} & Interface of the 16 part functions. \\
    Paint-over & \texttt{paintover/paint.txt} & Canvas~2D interface and the read-only queries on the render. \\
    \bottomrule
  \end{tabular}
\end{table}

\noindent{\bf Judge prompt.}
The judge's system prompt is reproduced below. Its user message holds the caption, the scene script
(beyond 8,000 characters, only its camera, light, sky and capture calls) and the capture preview $x_t$, with
no earlier review. If the reply contains no valid JSON object, the judge is asked once more: ``Reply
with the JSON object only.'' The coding agent receives the fixes as ``Independent photo editor on the photo
(realism 6/10). Fix these first:'' and the numbered problems and fixes. The helper list also names \texttt{car()},
which is preloaded but not described to the coding agent; no fix suggested it and no script called it.

\begin{lstlisting}[style=prompt]
You are a strict photo editor. You review one rendered image at a time: it should be a real photograph of what the caption describes. It was made with code: a Blender scene script (helpers such as mat(kind, wear=...), sky(), ground(), lawn(), tree(), scatter(), street(), room(), terrain(), forest(), studio(), car(), camera(pos, target, lens, fstop), capture(), lights), rendered with path tracing and developed like a camera. You get the caption, the scene script and the photo.

Judge the whole frame: what gives it away as a 3D render / CGI rather than a photograph taken by a person - surfaces too clean, new or uniform; missing wear, dirt, clutter and incidental objects; flat, uniform or implausible light; a painted-looking or too-perfect sky; plastic-looking materials; perfect alignment, symmetry or repetition; empty areas; missing depth and atmosphere; a camera position, lens or framing no photographer would use; wrong scale - and whether it shows what the caption says (viewpoint, framing, objects, colours, light).

Reply with JSON only:
{"realism": <1-10, 10 = indistinguishable from a real photograph>,
 "problems": [{"issue": "...", "fix": "..."}, {"issue": "...", "fix": "..."}, {"issue": "...", "fix": "..."}]}
The 3 problems are the ones that most give the image away, worst first. Every fix must be concrete against the script: name the call or line and give the new values or the code to add.
Only suggest fixes the script can make: objects, geometry, materials, lights, the sky, the camera (position, lens, f-stop, focus), exposure / look and capture(). The harness sets everything else after the script runs, so a fix that needs any of the following is wasted - never suggest it: importing or downloading models, scans, textures, HDRIs, photos or any other external file (the sandbox has no network and no files besides the script); changing the render resolution, aspect ratio, sample count, denoising, light bounces or motion blur; compositor or other post-processing nodes (the compositor is off).
\end{lstlisting}

\noindent{\bf Judge in the ablations.}
Without parts and scene kits, the helper list omits \texttt{street()}, \texttt{room()}, \texttt{terrain()},
\texttt{forest()}, \texttt{studio()} and \texttt{car()}. For Canvas~2D with our judge, the prompt makes only
the changes needed to review a Canvas~2D picture: it describes a JavaScript program that draws on the canvas,
adds ``drawing, illustration'' to what gives the image away, and limits fixes to what the Canvas~2D API can
draw; the criteria, the output format and the rule of three concrete fixes are unchanged. Beyond 8,000
characters, the judge sees only the end of the program.

\section{Harness Loop}
\label{app:algorithm}

\begin{algorithm}[h]
  \caption{\cevr{} (\cref{eq:loop}).}
  \label{alg:harness}
  \begin{algorithmic}
    \STATE {\bfseries Input:} caption $c$, coding agent $D$, judge $J$, 	turn limit $T$
    \STATE $h_0 \leftarrow [\text{system prompt},\, c]$
    \FOR{$t=1$ {\bfseries to} $T$}
    \STATE $a_t=(g_t,p_t,q_t) \sim D(\cdot\mid c,h_{t-1})$
    \STATE {\bfseries if} $a_t$ is \textsc{done} {\bfseries then break}
    \STATE $b_t \leftarrow \mathrm{Dev}(\mathrm{Render}(p_t))$ if $p_t$ runs, else $b_{t-1}$
    \STATE $r_t \leftarrow \mathrm{Paint}(\bar{q}_t,b_t)$; \ $x_t \leftarrow C_{\kappa_t}(r_t)$; \ $m_t \leftarrow$ render report
    \STATE $(s_t,F_t) \leftarrow J(c,\tilde{p}_t,x_t)$
    \STATE $h_t \leftarrow h_{t-1}\oplus(m_t,x_t,F_t)$, keeping the two latest images
    \ENDFOR
    \STATE $t^\ast \leftarrow \max\arg\max_{t} s_t$
    \STATE {\bfseries return} $\hat{x} = \mathrm{Fin}(r_{t^\ast})$
  \end{algorithmic}
\end{algorithm}

\noindent{\bf Execution details.}
The code blocks of a turn run in order, and after an error the remaining blocks are skipped. A
successful Python block becomes the new base image and clears earlier paint-overs. Before
execution, non-ASCII digits, which occur in 0--5\% of code turns depending on coding agent and harness, are normalized to ASCII.
Error messages return only the traceback of the agent's own script, and a failed or timed-out Blender render is reported to the coding agent without a retry.

\noindent{\bf Sandbox and render settings.}
Scripts run in Blender~4.5.17 with factory settings inside a bubblewrap sandbox without network
or environment variables. Data sets, credentials and outputs are not mounted, system and
Blender folders are read-only, and each render has a private working directory that is deleted
afterwards. Cycles renders on the GPU (OptiX) with 256 adaptive samples and at most 8 bounces,
without denoiser, motion blur or compositor; indirect light is clamped at 10 and glossy
reflections are blurred with a filter of 0.5. Render passes are read directly from a multilayer EXR file.

\noindent{\bf Paint-over.}
Paint-overs run in the Node.js sandbox of the Canvas~2D baseline, with 10\,s per block, seeded
random numbers and rollback of a block that fails. Read-only queries return the screen box,
coverage and depth of each object, the object or depth at a pixel, and object masks; drawing can
be restricted to the pixels inside or outside an object.

\noindent{\bf Feedback message.}
Each turn the coding agent receives one message with, in this order, the execution report, the
capture preview $x_t$, the capture settings with the object list, and the judge's fixes. A typical
report reads ``3D scene rendered (14.4\,s render). light meter: $-$0.1\,EV vs a normally exposed
photo; aerial haze (visibility 21\,km) on 41\% of the frame'', and a typical object entry
``water: x 0--511, y 180--366 $|$ 22.1\% $|$ 1047.49\,m'', giving screen box, coverage and median depth.

\section{Tool Library and Baselines}
\label{app:tools}

\Cref{tab:tools} lists the preloaded functions. All of them build procedural geometry and shader
nodes and load no image or asset. \Cref{tab:rawdiff} lists what Raw Blender and \cevr{} share and where they differ.

\begin{table}[!ht]
  \caption{\textbf{Tool library} available to the coding agent's scripts.}
  \label{tab:tools}
  \centering
  \small
  \renewcommand{\arraystretch}{1.12}
  \begin{tabular}{@{}l p{0.79\textwidth}@{}}
    \toprule
    Group & Functions \\
    \midrule
    Geometry & \texttt{box}, \texttt{sphere}, \texttt{cone}, \texttt{cylinder}, \texttt{plane}, \texttt{torus},
      \texttt{lathe}, \texttt{extrude}, \texttt{tube}, \texttt{blob}, \texttt{text},
      \texttt{mesh\_object}, \texttt{copy}, \texttt{scatter}, \texttt{height\_at} \\
    Materials & \texttt{mat}: 30 kinds with color, roughness, metalness, wear and scale;
      \texttt{surface}: 13 metric patterns (brick, stone, siding, planks, corrugated sheet, concrete,
      plaster, tile, slate, shingle, seamed metal, copper, thatch) \\
    Light & \texttt{sky} (sunny, hazy, low sun, golden, dusk, overcast, fog, night), \texttt{world},
      \texttt{area\_light}, \texttt{point\_light}, \texttt{spot\_light}, \texttt{flash} \\
    Camera & \texttt{camera} (position, target, lens, f-stop, focus, roll), \texttt{capture} \\
    Vegetation & \texttt{ground}, \texttt{lawn}, \texttt{tree}, \texttt{hair} \\
    Scene kits & \texttt{terrain}, \texttt{forest}, \texttt{street}, \texttt{room}, \texttt{studio},
      \texttt{water}, \texttt{fog}, \texttt{glazing}, \texttt{truss}, \texttt{cable} \\
    Parts & \texttt{wall} (with door and window openings), \texttt{roof} (8 shapes), \texttt{window}, \texttt{door},
      \texttt{planks}, \texttt{railing}, \texttt{panel}, \texttt{wheel}, \texttt{loft}, \texttt{fin},
      \texttt{ladder}, \texttt{lamp}, \texttt{sign}, \texttt{rock}, \texttt{reeds}, \texttt{snow\_cover} \\
    \bottomrule
  \end{tabular}
\end{table}

\begin{table}[!ht]
  \caption{\textbf{Raw Blender and \cevr{}.} Coding agent, settings, turn limit and resolution are the same.}
  \label{tab:rawdiff}
  \centering
  \small
  \renewcommand{\arraystretch}{1.12}
  \begin{tabular}{l l l}
    \toprule
    & Raw Blender & \cevr{} \\
    \midrule
    Renderer & Cycles, 256 samples, sandboxed & same \\
    View transform & AgX & AgX, medium-high contrast by default \\
    Finishing & levels, saturation, JPEG & same \\
    Prompt & Canvas~2D prompt for \texttt{bpy} & \cref{tab:prompt} \\
    First request & ``Draw the following picture'' & ``Create a photograph'' \\
    Tool library & \nmark & \tick \\
    Auto-wear, haze, meter correction, preview & \nmark & \tick \\
    Object list and meter reading & \nmark & \tick \\
    Paint-over & \nmark & \tick \\
    Judge and best-turn selection & \nmark & \tick \\
    \bottomrule
  \end{tabular}
\end{table}

\section{Data}
\label{app:data}

The ten classes are airliner (n02690373), alp (n09193705), barn (n02793495), church (n03028079),
container ship (n03095699), garbage truck (n03417042), greenhouse (n03457902), lakeside
(n09332890), suspension bridge (n04366367) and water tower (n04562935). The 100 captions have 82
to 127 words, with a mean of 100. Each describes the subject and its position, the surroundings, the light and
the camera. Two examples follow, both drawn by every harness in \cref{fig:qualitative}:

\begin{quote}
\emph{Barn.} A red gambrel-roofed barn with a dark green roof and white trim sits left of center, its
front facing the viewer, with a large white-framed sliding door and three small dormers on the
roof. A white silo with a copper-colored cap stands behind it to the right, and a low brick
building lies further right. Dark tree trunks frame the left and right edges, with foliage
hanging across the top. A green lawn with long tree shadows fills the foreground under a clear
blue sky. Low-angle, eye-level view in late-afternoon sunlight from the left.

\emph{Water tower.} A tall water tower stands at the center of the frame. It has a wide, round, flat-topped
tank held up by a lattice of steel legs and cross-bracing, and it is mostly in silhouette. The
bright sun sits low on the right, just beside the legs. It sends long rays across the sky and a
pink lens flare onto the tower. Dark evergreen trees stand on the left and along the horizon. A
grassy lawn in the foreground carries long shadows. The sky is deep blue. The shot is taken from
a low angle, looking up.
\end{quote}

\section{Additional Results}
\label{app:results}

\noindent{\bf Share of the gap closed.}
\Cref{tab:closed} expresses \cref{tab:main} as the share of the distance from Canvas~2D to the
real-photograph floor that each harness closes. \cevr{} closes more than Raw Blender on every
metric, with each coding agent. The share is largest on Color KD (78\%, 84\%, 97\% and 98\%), reaches 40--60\% on KD and 31--52\% on recall, and is at most 20\% on CMMD and coverage.

\begin{table}[!ht]
  \caption{\textbf{Share of the gap closed} (\%): $(\text{Canvas~2D}-\text{harness})/(\text{Canvas~2D}-\text{floor})$,
    from \cref{tab:main}.}
  \label{tab:closed}
  \centering
  \small
  \renewcommand{\arraystretch}{1.12}
  \begin{tabular}{ll *{9}{S[table-format=-2.0]}}
    \toprule
    & & \multicolumn{4}{c}{Kernel distance} & \multicolumn{2}{c}{Fr\'echet distance}
      & \multicolumn{3}{c}{DINOv2 manifold} \\
    \cmidrule(lr){3-6}\cmidrule(lr){7-8}\cmidrule(lr){9-11}
    Coding Agent & Harness & {CMMD} & {KD} & {KID} & {Color KD} & {DINOv2} & {CLIP} & {Realism} & {Recall} & {Coverage} \\
    \midrule
    \multirow{2}{*}{astra-6.2} & Raw Blender & 1 & 20 & -21 & 34 & 3 & -3 & 5 & 5 & 0 \\
      & \cevr{} & \best 13 & \best 46 & \best 11 & \best 78 & \best 25 & \best 12 & \best 20 & \best 44 & \best 18 \\
    \midrule
    \multirow{2}{*}{sol-6.2} & Raw Blender & 12 & 11 & 2 & 60 & 0 & 7 & 12 & 21 & 2 \\
            & \cevr{} & \best 17 & \best 40 & \best 21 & \best 84 & \best 18 & \best 14 & \best 25 & \best 50 & \best 9 \\
    \midrule
    \multirow{2}{*}{Opus~5.5} & Raw Blender & -10 & 27 & -62 & 70 & 4 & -11 & 1 & 13 & 2 \\
      & \cevr{} & \best 4 & \best 56 & \best 49 & \best 97 & \best 39 & \best 4 & \best 28 & \best 31 & \best 15 \\
    \midrule
    \multirow{2}{*}{Fable~5.2} & Raw Blender & -4 & 28 & -13 & 72 & 12 & -1 & 9 & 21 & 7 \\
      & \cevr{} & \best 7 & \best 60 & \best 57 & \best 98 & \best 36 & \best 11 & \best 27 & \best 52 & \best 20 \\
    \bottomrule
  \end{tabular}
\end{table}

\noindent{\bf Judge-selected turn.}
\Cref{tab:picked} compares the turn the judge scores highest, which all other tables evaluate, with
the last turn. The two images differ for 24 captions with astra-6.2 and 25 with sol-6.2, but the results
barely change.

\begin{table}[!ht]
  \caption{\textbf{Judge-selected turn and last turn} (\cevr{}, $n=100$; columns as in \cref{tab:main}).}
  \label{tab:picked}
  \centering
  \small
  \renewcommand{\arraystretch}{1.12}
  \begin{tabular}{ll S[table-format=1.3] S[table-format=1.3] S[table-format=1.2] S[table-format=1.3]
      S[table-format=4.0] S[table-format=3.1] S[table-format=1.3] S[table-format=1.3] S[table-format=1.2]}
    \toprule
    Coding Agent  & Turn & {CMMD} & {KD} & {KID} & {Color KD} & {DINOv2} & {CLIP} & {Realism} & {Recall} & {Coverage} \\
    \midrule
    \multirow{2}{*}{astra-6.2} & Selected & 0.911 & 0.457 & 7.07 & 0.385 & 1742 & 129.4 & 0.788 & 0.756 & 1.27 \\
      & Last & 0.909 & 0.462 & 6.92 & 0.310 & 1740 & 129.0 & 0.789 & 0.748 & 1.27 \\
    \midrule
    \multirow{2}{*}{sol-6.2} & Selected & 0.935 & 0.513 & 5.69 & 0.327 & 1777 & 131.5 & 0.774 & 0.736 & 1.02 \\
      & Last & 0.939 & 0.515 & 5.93 & 0.326 & 1763 & 131.1 & 0.778 & 0.732 & 0.97 \\
    \bottomrule
  \end{tabular}
\end{table}

\noindent{\bf Leaving out one class.}
\Cref{tab:loo} removes one class at a time from both the generated and the reference set. \cevr{}
has the lowest CMMD and KD in every case and with both coding agents. Single classes of ten images are
noisier: within one class, \cevr{} has the lowest KD for nine classes with astra-6.2 and seven with
sol-6.2, and the lowest CMMD for seven with each. On garbage trucks it has the highest CMMD with both
coding agents, and on airliners its KD is behind Raw Blender with both.

\begin{table}[!ht]
  \caption{\textbf{Leaving out one class} ($n=90$; CMMD and KD $\downarrow$). C: Canvas~2D, R: Raw Blender, I: \cevr{}.}
  \label{tab:loo}
  \centering
  \small
  \setlength{\tabcolsep}{4.5pt}
  \renewcommand{\arraystretch}{1.08}
  \begin{tabular}{l *{12}{S[table-format=1.3]}}
    \toprule
    & \multicolumn{6}{c}{astra-6.2} & \multicolumn{6}{c}{sol-6.2} \\
    \cmidrule(lr){2-7}\cmidrule(lr){8-13}
    & \multicolumn{3}{c}{CMMD} & \multicolumn{3}{c}{KD} & \multicolumn{3}{c}{CMMD} & \multicolumn{3}{c}{KD} \\
    \cmidrule(lr){2-4}\cmidrule(lr){5-7}\cmidrule(lr){8-10}\cmidrule(lr){11-13}
    Class left out & {C} & {R} & {I} & {C} & {R} & {I} & {C} & {R} & {I} & {C} & {R} & {I} \\
    \midrule
    airliner & 1.088 & 1.047 & \best 0.925 & 0.994 & 0.815 & \best 0.525 & 1.172 & 1.017 & \best 0.958 & 1.000 & 0.896 & \best 0.587 \\
    barn & 1.011 & 1.013 & \best 0.878 & 0.864 & 0.671 & \best 0.462 & 1.103 & 0.984 & \best 0.903 & 0.890 & 0.754 & \best 0.509 \\
    church & 1.028 & 1.035 & \best 0.930 & 0.918 & 0.750 & \best 0.513 & 1.117 & 0.990 & \best 0.955 & 0.899 & 0.818 & \best 0.564 \\
    container ship & 1.089 & 1.096 & \best 0.944 & 0.938 & 0.749 & \best 0.479 & 1.177 & 1.050 & \best 0.976 & 0.926 & 0.815 & \best 0.543 \\
    garbage truck & 1.098 & 1.071 & \best 0.910 & 0.885 & 0.681 & \best 0.434 & 1.174 & 1.031 & \best 0.934 & 0.867 & 0.777 & \best 0.520 \\
    greenhouse & 1.086 & 1.084 & \best 0.948 & 0.940 & 0.764 & \best 0.504 & 1.154 & 1.020 & \best 0.990 & 0.945 & 0.854 & \best 0.564 \\
    suspension bridge & 1.024 & 1.005 & \best 0.884 & 0.938 & 0.763 & \best 0.516 & 1.109 & 0.949 & \best 0.897 & 0.928 & 0.831 & \best 0.574 \\
    water tower & 1.050 & 1.050 & \best 0.941 & 0.914 & 0.746 & \best 0.492 & 1.152 & 0.997 & \best 0.945 & 0.903 & 0.807 & \best 0.538 \\
    alp & 1.022 & 1.011 & \best 0.880 & 0.836 & 0.646 & \best 0.418 & 1.105 & 0.954 & \best 0.909 & 0.842 & 0.700 & \best 0.467 \\
    lakeside & 1.031 & 0.992 & \best 0.897 & 0.855 & 0.673 & \best 0.475 & 1.106 & 0.970 & \best 0.911 & 0.861 & 0.756 & \best 0.513 \\
    \bottomrule
  \end{tabular}
\end{table}

\noindent{\bf Cost.}
\Cref{tab:cost} gives cost and time in the test run. With both baselines the coding agent usually replies \textsc{done}
early, whereas \cevr{} uses most of its six replies, and with Opus~5.5 and Fable~5.2 all six in every run; the judge
accounts for \$0.06--0.07 per image. Machines were shared and their load varied, so times, such as the longer
renders with Opus~5.5, are only indicative. In the ablations, an image costs \$0.50 without the judge, as the coding agent
stops earlier (4.4 replies), \$1.11 without parts and kits, and \$0.65 for Canvas~2D with our judge, against \$0.33 for Canvas~2D alone in the test run.

\begin{table}[!ht]
  \caption{\textbf{Cost per image} ($n=100$ per row). Replies include \textsc{done}; render is the median per code turn, agent and judge are means.}
  \label{tab:cost}
  \centering
  \small
  \renewcommand{\arraystretch}{1.12}
  \begin{tabular}{ll S[table-format=1.2] S[table-format=2.1] S[table-format=1.2] S[table-format=1.2] S[table-format=2.0] S[table-format=2.0] S[table-format=2.0]}
    \toprule
    Coding Agent  & Harness & {USD} & {Median min} & {Replies} & {Code turns} & {Agent (s)} & {Render (s)} & {Judge (s)} \\
    \midrule
    \multirow{3}{*}{astra-6.2} & Canvas~2D & 0.33 & 2.8 & 5.01 & 3.94 & 26 & 7 & {--} \\
      & Raw Blender & 0.37 & 2.6 & 2.89 & 1.79 & 46 & 13 & {--} \\
      & \cevr{} & 1.10 & 7.7 & 5.92 & 5.38 & 47 & 12 & 18 \\
    \midrule
    \multirow{3}{*}{sol-6.2} & Canvas~2D & 0.12 & 3.0 & 4.31 & 3.16 & 47 & 1 & {--} \\
      & Raw Blender & 0.14 & 4.1 & 2.69 & 1.68 & 93 & 12 & {--} \\
            & \cevr{} & 0.59 & 11.3 & 6.00 & 5.88 & 80 & 14 & 14 \\
    \midrule
    \multirow{3}{*}{Opus~5.5} & Canvas~2D & 0.21 & 1.3 & 4.43 & 3.53 & 15 & 1 & {--} \\
      & Raw Blender & 0.54 & 5.8 & 5.29 & 4.45 & 30 & 34 & {--} \\
      & \cevr{} & 1.00 & 15.4 & 6.00 & 6.00 & 42 & 31 & 17 \\
    \midrule
    \multirow{3}{*}{Fable~5.2} & Canvas~2D & 0.30 & 0.9 & 2.66 & 1.66 & 21 & {$<$1} & {--} \\
      & Raw Blender & 0.81 & 4.0 & 3.53 & 2.54 & 38 & 14 & {--} \\
      & \cevr{} & 2.66 & 14.5 & 6.00 & 6.00 & 66 & 14 & 22 \\
    \bottomrule
  \end{tabular}
\end{table}

\noindent{\bf Execution errors.}
If the last code block fails, the output is the last state that succeeded. This affects five Canvas~2D
images with astra-6.2 and five \cevr{} images with sol-6.2, all of which are kept in the results. Canvas~2D with
astra-6.2 has 54 failed blocks in total, 43 of them timeouts at the 10\,s limit, which may depend on machine load.

\noindent{\bf Judge context.}
The judge sees the full script up to 8,000 characters and an excerpt beyond that. Longer scripts occur in 205 of
538 judged turns with astra-6.2 and in 547 of 588 with sol-6.2, so with sol-6.2 it mostly sees the excerpt.

\noindent{\bf Finishing.}
\Cref{tab:fincmmd} extends \cref{tab:finishing} to CMMD, and \cref{tab:nofin} gives the primary metrics and KID without
finishing. Unfinished, Canvas~2D has the lowest CMMD with both coding agents, while \cevr{} has the lowest KD and KID.

\begin{table}[!ht]
  \caption{\textbf{Finishing ablation on CMMD} (astra-6.2, $n=100$; $\downarrow$). Levels include the saturation
    scaling of 0.9.}
  \label{tab:fincmmd}
  \centering
  \small
  \renewcommand{\arraystretch}{1.12}
  \begin{tabular}{l *{4}{S[table-format=1.3]}}
    \toprule
    Harness & {None} & {Levels} & {JPEG} & {Both} \\
    \midrule
    Canvas~2D & \best 1.189 & \best 1.054 & \best 1.125 & 1.050 \\
    Raw Blender & 1.726 & 1.224 & 1.327 & 1.037 \\
    \cevr{} & 1.536 & 1.135 & 1.154 & \best 0.911 \\
    \bottomrule
  \end{tabular}
\end{table}

\begin{table}[!ht]
  \caption{\textbf{Without finishing} ($n=100$; $\downarrow$).}
  \label{tab:nofin}
  \centering
  \small
  \renewcommand{\arraystretch}{1.12}
  \begin{tabular}{l *{2}{S[table-format=1.3] S[table-format=1.3] S[table-format=1.2]}}
    \toprule
    & \multicolumn{3}{c}{astra-6.2} & \multicolumn{3}{c}{sol-6.2} \\
    \cmidrule(lr){2-4}\cmidrule(lr){5-7}
    Harness & {CMMD} & {KD} & {KID} & {CMMD} & {KD} & {KID} \\
    \midrule
    Canvas~2D & \best 1.189 & 1.179 & 8.76 & \best 1.287 & 1.162 & 7.46 \\
    Raw Blender & 1.726 & 0.977 & 8.68 & 1.608 & 1.066 & 6.65 \\
    \cevr{} & 1.536 & \best 0.698 & \best 6.37 & 1.572 & \best 0.821 & \best 4.83 \\
    \bottomrule
  \end{tabular}
\end{table}

\noindent{\bf Precision and density.}
\Cref{tab:pd} gives the precision of \citet{kynkaanniemi2019pr} and the density of \citet{naeem2020dc} on
DINOv2 features with $k=5$, as for realism, recall and coverage. \cevr{} leads in density but not in precision.

\begin{table}[!ht]
  \caption{\textbf{Precision and density} (DINOv2, $n=100$; $\uparrow$).}
  \label{tab:pd}
  \centering
  \small
  \renewcommand{\arraystretch}{1.12}
  \begin{tabular}{l *{2}{S[table-format=1.2] S[table-format=1.3]}}
    \toprule
    & \multicolumn{2}{c}{astra-6.2} & \multicolumn{2}{c}{sol-6.2} \\
    \cmidrule(lr){2-3}\cmidrule(lr){4-5}
    Harness & {Precision} & {Density} & {Precision} & {Density} \\
    \midrule
    \textit{Real photographs} & 0.91 & 0.980 & 0.91 & 0.980 \\
    Canvas~2D & \best 0.67 & 0.312 & 0.60 & 0.292 \\
    Raw Blender & 0.65 & 0.300 & \best 0.70 & 0.330 \\
    \cevr{} & 0.64 & \best 0.392 & 0.64 & \best 0.334 \\
    \bottomrule
  \end{tabular}
\end{table}

\noindent{\bf Classifier test.}
\Cref{tab:c2st} reports a classifier two-sample test (C2ST; \citealp{lopezpaz2017c2st}): an L2-regularized logistic
regression on frozen features separates 100 generated images from 100 class-matched reference photographs, with
five-fold cross-validation and five seeds. All harnesses remain easy to separate; \cevr{} is lowest or tied in every column.

\begin{table}[!ht]
  \caption{\textbf{C2ST accuracy} (mean over five seeds; $\downarrow$, chance 0.5).}
  \label{tab:c2st}
  \centering
  \small
  \renewcommand{\arraystretch}{1.12}
  \begin{tabular}{l *{6}{S[table-format=1.3]}}
    \toprule
    & \multicolumn{3}{c}{astra-6.2} & \multicolumn{3}{c}{sol-6.2} \\
    \cmidrule(lr){2-4}\cmidrule(lr){5-7}
    Harness & {DINOv2} & {CLIP} & {Inception} & {DINOv2} & {CLIP} & {Inception} \\
    \midrule
    \textit{Real photographs} & 0.488 & 0.487 & 0.489 & 0.488 & 0.487 & 0.489 \\
    Canvas~2D & 0.981 & 0.996 & 0.875 & 0.986 & 0.995 & 0.839 \\
    Raw Blender & 0.957 & \best 0.992 & 0.849 & 0.963 & 0.993 & 0.843 \\
    \cevr{} & \best 0.953 & \best 0.992 & \best 0.804 & \best 0.942 & \best 0.988 & \best 0.796 \\
    \bottomrule
  \end{tabular}
\end{table}

\begin{figure}[!ht]
  \centering
  \includegraphics[width=\textwidth]{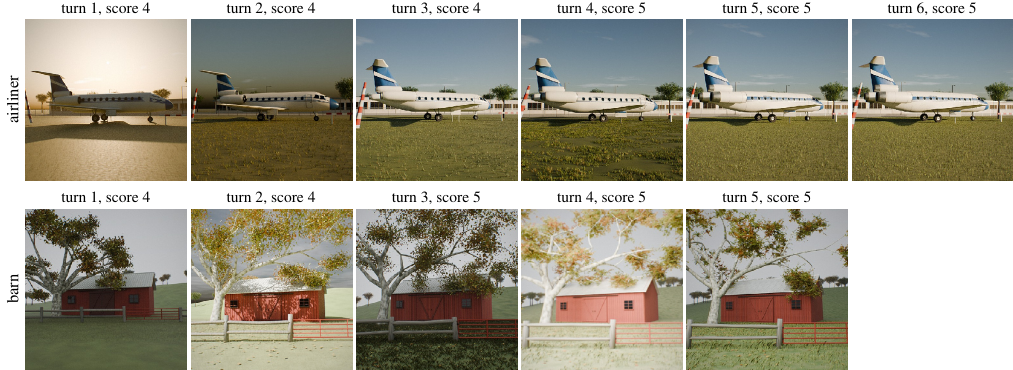}
  \caption{\textbf{Turns of two runs} (\cevr{}, astra-6.2): previews before finishing, with the
    judge's realism score.}
  \label{fig:turns}
\end{figure}

\noindent{\bf Judge scores.}
\Cref{tab:judge} summarizes the judge's best score in each run of \cevr{}. Most runs reach 5 or 6 of 10, and
the best score falls in turn 5 or 6 for 79 runs with astra-6.2 and 90 with sol-6.2. With both
coding agents, alps score lowest (4.8 and 4.9) and water towers highest (6.6). The last scored turn averages 5.55 with astra-6.2 and 5.61 with sol-6.2, against 5.78 and 5.86 for the best one, so some runs get
worse at the end in the judge's view. These scores guide the
loop and are not an evaluation metric. \Cref{fig:turns} shows two runs: the score rises slowly, from 4
to 5, while light and exposure change strongly between turns.

\begin{table}[!ht]
  \caption{\textbf{Judge scores of \cevr{}}: number of runs (of 100 per coding agent) by best score and by the turn
    that received it.}
  \label{tab:judge}
  \centering
  \small
  \renewcommand{\arraystretch}{1.12}
  \begin{tabular}{l *{5}{S[table-format=2.0]} S[table-format=1.2] @{\hskip 2em} *{4}{S[table-format=2.0]}}
    \toprule
    & \multicolumn{6}{c}{Best score} & \multicolumn{4}{c}{Turn of best score} \\
    \cmidrule(r{2em}){2-7}\cmidrule{8-11}
    Coding Agent & {4} & {5} & {6} & {7} & {8} & {Mean} & {3} & {4} & {5} & {6} \\
    \midrule
    astra-6.2 & 5 & 29 & 50 & 15 & 1 & 5.78 & 7 & 14 & 47 & 32 \\
    sol-6.2 & 4 & 25 & 52 & 19 & 0 & 5.86 & 4 & 6 & 26 & 64 \\
    \bottomrule
  \end{tabular}
\end{table}

\begin{figure}[!ht]
  \centering
  \includegraphics[width=\textwidth]{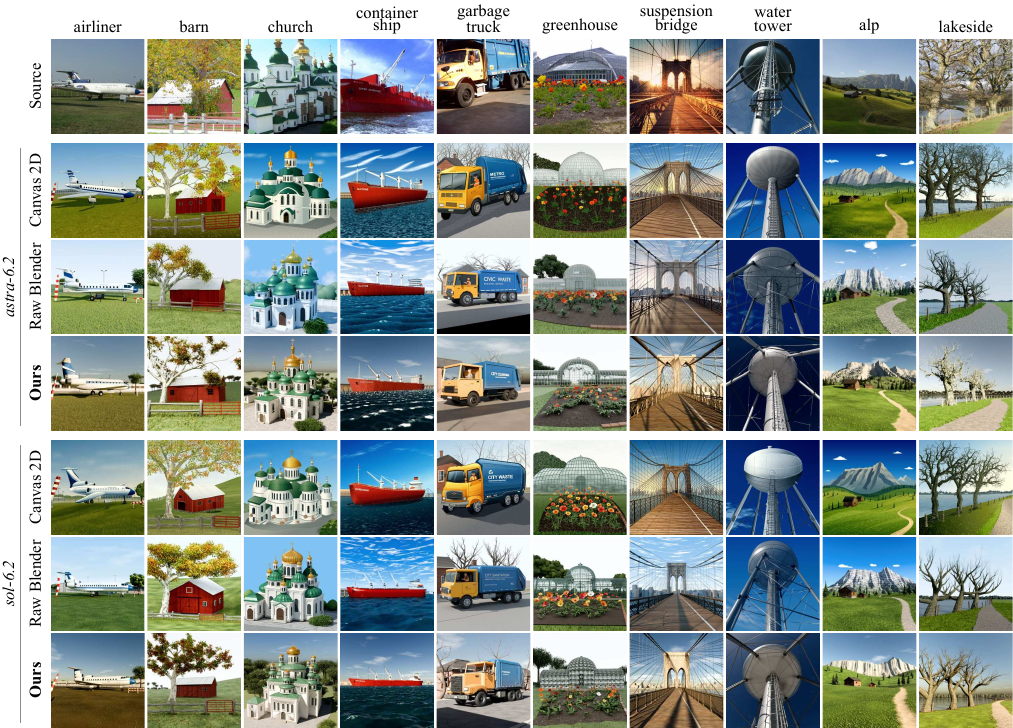}
  \caption{\textbf{First caption of each class}, drawn by astra-6.2 and sol-6.2.}
  \label{fig:fixed}
\end{figure}

\begin{figure}[!ht]
  \centering
  \includegraphics[width=\textwidth]{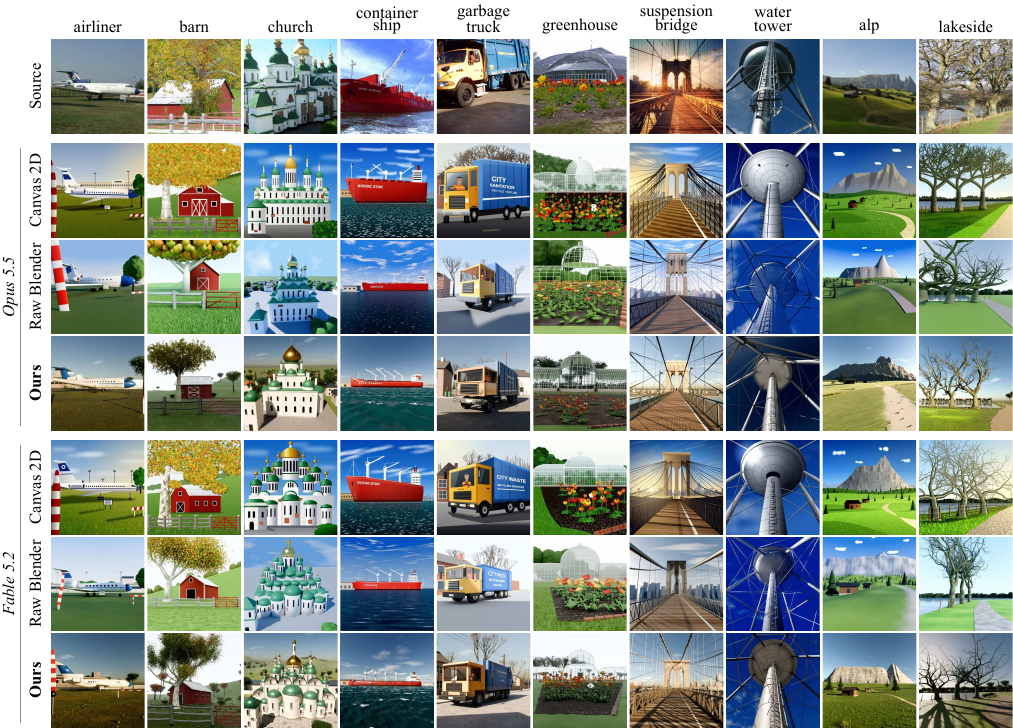}
  \caption{\textbf{First caption of each class}, drawn by Opus~5.5 and Fable~5.2.}
  \label{fig:fixed2}
\end{figure}

\begin{figure}[!ht]
  \centering
  \includegraphics[width=\textwidth]{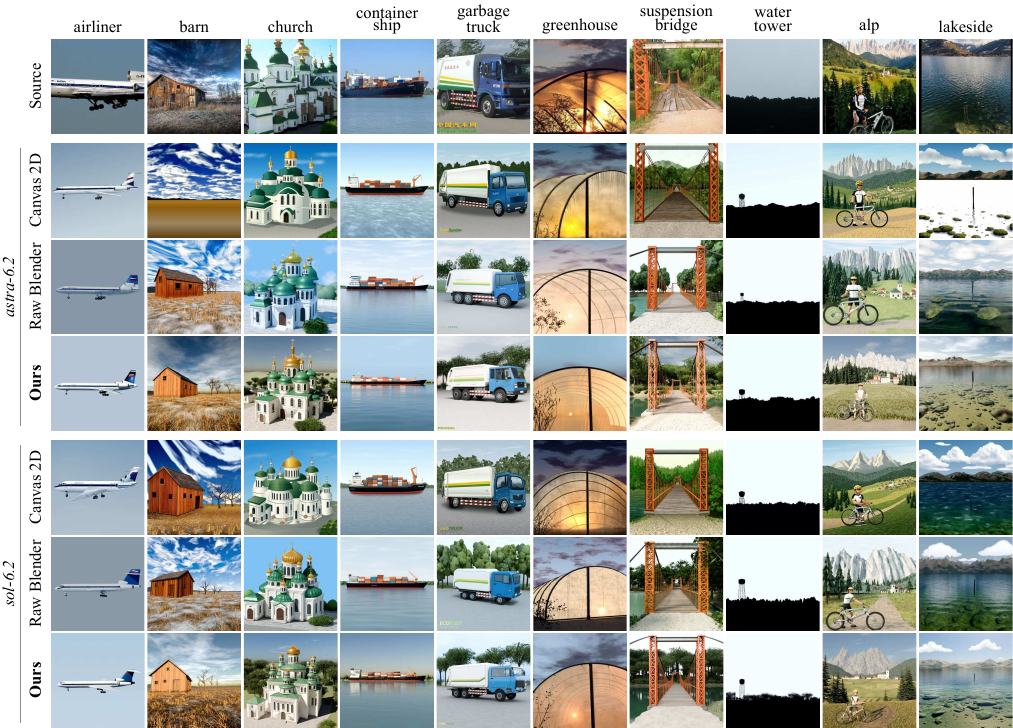}
  \caption{\textbf{A random caption of each class}, drawn by astra-6.2 and sol-6.2.}
  \label{fig:random}
\end{figure}

\begin{figure}[!ht]
  \centering
  \includegraphics[width=\textwidth]{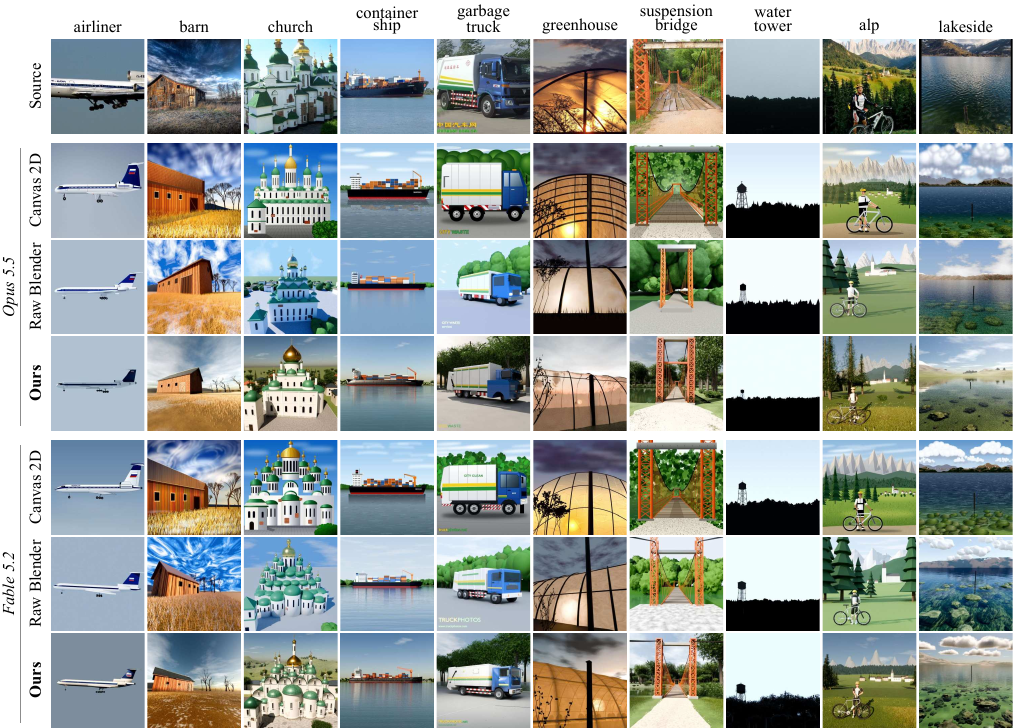}
  \caption{\textbf{A random caption of each class}, drawn by Opus~5.5 and Fable~5.2.}
  \label{fig:random2}
\end{figure}

\noindent{\bf More examples.}
\Cref{fig:fixed,fig:fixed2} compare the three harnesses with each of the four coding agents on the first
caption of each class by image id, the captions used in \cref{fig:models}. \Cref{fig:random,fig:random2}
repeat the comparison on one caption per class drawn at random, the same for every coding agent. In every
figure, the top row is the source photograph, which no harness sees.

\end{document}